\documentclass[conference]{IEEEtran}
\IEEEoverridecommandlockouts

\usepackage{cite}
\usepackage{amsmath,amssymb,amsfonts}
\usepackage{algorithmic}
\usepackage{graphicx}
\usepackage{textcomp}
\usepackage{xcolor}
\usepackage{booktabs}
\usepackage{multirow}
\usepackage{enumitem}
\usepackage{url}
\usepackage[hidelinks]{hyperref}

\def\BibTeX{{\rm B\kern-.05em{\sc i\kern-.025em b}\kern-.08em
    T\kern-.1667em\lower.7ex\hbox{E}\kern-.125emX}}

\begin{document}

\title{Drift-Proof RAG: Contrastive Hypothesis and Debate for Robust Rare Disease Diagnosis}


\author{
\IEEEauthorblockN{
Qi Yang, Hao Wang\IEEEauthorrefmark{1},
Maolin Liu, and Ruibin Liu
}
\IEEEauthorblockA{
\textit{Shanghai University}\\
Shanghai, China\\
\{yang-qi, wang-hao, liumaolin, lrb\}@shu.edu.cn
}
}

\maketitle

\begingroup
\renewcommand{\thefootnote}{\fnsymbol{footnote}}
\footnotetext[1]{Corresponding Author.}
\endgroup

\begin{abstract}
Retrieval-Augmented Generation (RAG) is increasingly used in medical Large Language Models, but its reliability degrades for rare disease diagnosis due to a phenomenon we characterize as \textbf{Retrieval-Induced Reasoning Drift}: standard retrievers, biased by the disproportionate representation of common diseases in medical corpora, tend to surface semantically relevant but diagnostically generic evidence, overshadowing the subtle cues needed for long-tail diagnosis. Building on the insight that causal structure can improve retrieval filtering, we instantiate this principle specifically for the differential-diagnosis setting, where the goal is not merely causal filtering but \emph{actively surfacing evidence that discriminates a rare condition from its common mimics}. We propose \textbf{Drift-Proof RAG}, integrating causal-pattern-guided pseudo-queries that align retrieval with diagnostic logic, \textbf{Contrastive Causal Hypothesis Expansion}, which uses generated counterfactual common-disease mimics to down-weight non-discriminative evidence, and \textbf{multi-agent debate verification} over knowledge-graph reasoning paths to filter causally unsupported chains. We evaluate on general medical QA (MIRAGE, GraphRAG-Bench) and on a rare-disease diagnostic subset (MedR-Bench), and we report where our contrastive down-weighting mechanism requires safeguards to avoid suppressing clinically necessary but non-specific findings. Results show consistent gains on both general and rare-disease evaluation, together with a cost analysis illustrating when the added retrieval-reasoning machinery is and is not worth its overhead.
\end{abstract}


\section{Introduction}

Large Language Models (LLMs) are increasingly explored for medical question answering and clinical decision support, achieving strong results on professional exams and expert benchmarks; however, real-world medical deployment is high-stakes, where unsupported generations and hallucinations can directly compromise reliability and safety~\cite{ji2023}. Unlike general-domain dialogue, medical reasoning requires integrating heterogeneous clinical cues and following implicit, often non-linear diagnostic logic, so fluency alone does not guarantee factuality. Retrieval augmentation is therefore widely adopted to improve grounding by conditioning generation on external evidence~\cite{karpukhin2020,guu2020,shi2023}. In medicine, retrieval is particularly attractive because knowledge is specialized and fast-evolving, and clinical workflows naturally rely on evidence collection and hypothesis elimination, yet its benefits hinge on retrieving diagnostically discriminative evidence and integrating it reliably with the patient presentation.

In practice, retrieval augmentation is not universally beneficial: under imperfect retrieval, LLMs can be distracted by irrelevant, conflicting, or adversarially plausible documents, degrading answers even when correct evidence is present~\cite{park2024,yoran2024,yu2024}. This brittleness is amplified in multi-hop settings, where seemingly plausible but incorrect reasoning paths can hijack the model's attention and decision process~\cite{bhuiya2024}. Retrieval also interacts with the long-tail distribution of knowledge---LMs tend to recall popular facts well, whereas rare entity--relation pairs rely more on external evidence~\cite{kandpal2023,mallen2023}, and indiscriminate retrieval can even hurt frequent queries~\cite{maekawa2024}. These risks become critical for rare disease diagnosis: although rare diseases collectively affect a substantial population, diagnosis is often delayed because rare conditions frequently mimic common disorders, while medical corpora disproportionately emphasize common diseases, creating a structural retrieval imbalance that biases retrievers toward common-disease passages with stronger lexical/semantic signatures, overshadowing subtle rare-disease cues.

\begin{figure*}[t]
    \centering
    \includegraphics[width=0.85\linewidth]{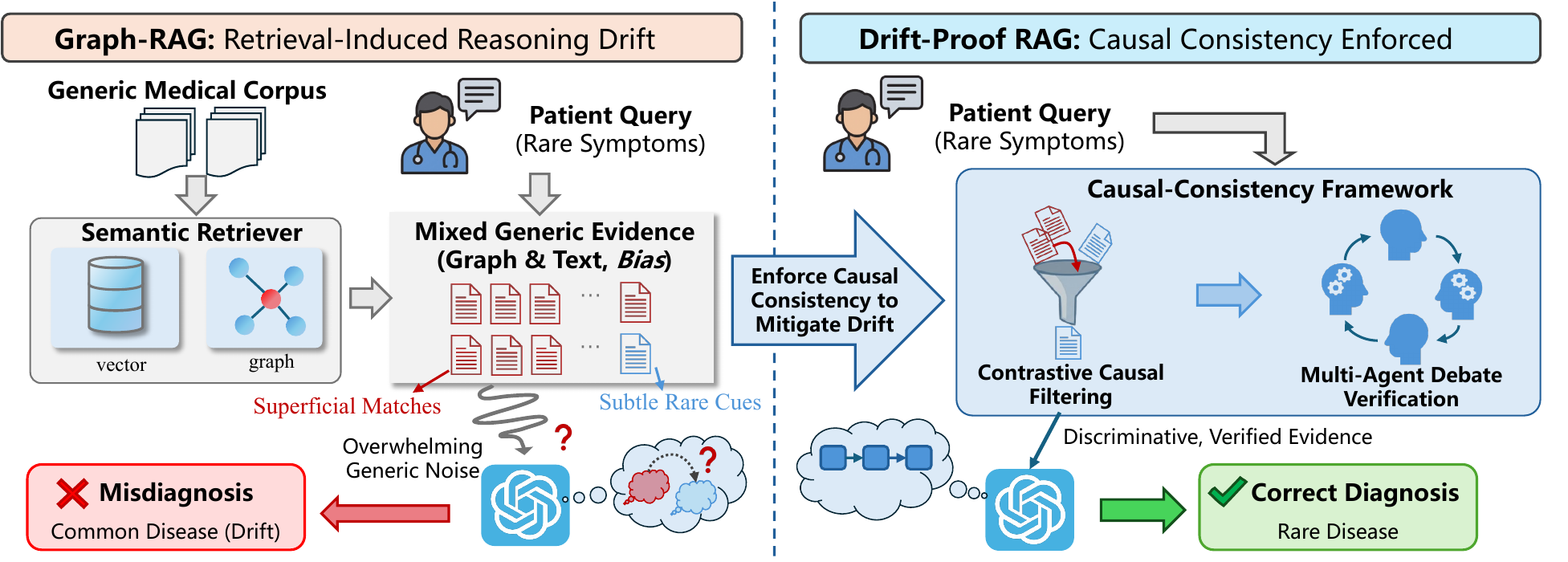}
    \caption{Comparison between Graph-RAG and Drift-Proof RAG. Standard semantic retrieval (left) is prone to Retrieval-Induced Reasoning Drift, where superficial matches from common diseases overshadow subtle rare cues. In contrast, Drift-Proof RAG (right) enforces diagnostic consistency via Contrastive Causal Filtering and Multi-Agent Debate Verification. This framework effectively filters out generic noise to retrieve discriminative evidence, ensuring accurate diagnosis for rare diseases.}
    \label{fig:framework}
\vspace{-3mm}
\end{figure*}

As illustrated in Fig.~\ref{fig:framework}, we identify a critical failure mode in medical RAG for long-tail diagnosis, termed \textbf{Retrieval-Induced Reasoning Drift}: a patient query describing rare symptoms is routed through a semantic retriever, which surfaces semantically related yet diagnostically generic evidence biased toward common diseases, creating a gap between semantic relevance and diagnostic utility. Consequently, an LLM may begin with a correct hypothesis but drift to an incorrect common-disease conclusion after integrating plausible retrieved context.

To mitigate this drift, we propose \textbf{Drift-Proof RAG}, a framework that enforces diagnostic consistency throughout retrieval and reasoning. Building on the insight that causal structure can improve retrieval filtering~\cite{kiciman2024,causalrag}, we adapt this principle to the differential-diagnosis setting: our goal is not merely filtering by causal relevance, but actively surfacing evidence that discriminates a rare condition from its common mimics---a distractor can be causally valid yet diagnostically uninformative. Our framework retrieves over both structured medical knowledge graphs and unstructured documents, constructs pseudo-questions from canonical diagnostic causal patterns aligned with decomposed sub-queries, applies Contrastive Causal Hypothesis Expansion to down-weight non-discriminative evidence via generated counterfactual common-disease confounders, and filters unsupported reasoning paths through multi-agent debate verification~\cite{du2023,chan2023}. Extensive experiments on common and rare disease benchmarks demonstrate that Drift-Proof RAG significantly outperforms strong baselines, effectively correcting retrieval-induced reasoning drift.

In summary, our key contributions are as follows:
\begin{itemize}[nosep]
\item We characterize \textbf{Commonality Bias} as a concrete failure mode behind retrieval-induced reasoning drift in rare disease diagnosis, and propose a diagnostically-constrained multi-source retrieval scheme that jointly queries medical knowledge graphs and clinical documents to mitigate this bias.
\item We propose \textbf{Drift-Proof RAG}, a retrieval--reasoning framework that integrates pattern-guided pseudo-query modeling, contrastive hypothesis expansion with a necessity-floor safeguard, and multi-agent debate-based verification. Our framework builds on and differentiates from prior causal-RAG work~\cite{causalrag} by targeting the differential-diagnosis setting.
\item Our approach achieves consistent improvements on both common- and rare-disease diagnostic benchmarks, and we provide a cost analysis to characterize when and why the added retrieval-reasoning machinery helps.
\end{itemize}

\section{Related Work}

\subsection{Medical QA with LLMs and Retrieval Augmentation}

LLMs have shown strong performance in medical QA~\cite{singhal2023}, but hallucinations motivate retrieval-grounded generation. Text retrievers such as MedCPT~\cite{jin2023} and Contriever~\cite{izacard2022} improve evidence access, yet semantic relevance does not necessarily imply diagnostic discriminativeness. Graph-based systems, including GraphRAG~\cite{edge2025}, HippoRAG~\cite{gutierrez2025}, and MedGraphRAG~\cite{wu2024}, support structured and multi-hop evidence retrieval, but may still surface broadly relevant relations that fail to distinguish rare diseases from common mimics.

\subsection{Robustness and Consistency in the Reasoning Process}

RAG is vulnerable to irrelevant or adversarial evidence~\cite{park2024,xu2024} and plausible multi-hop distractors~\cite{bhuiya2024}. Prior work addresses these issues through self-critique~\cite{asai2023}, context compression~\cite{gao2022}, post-hoc verification~\cite{manakul2023}, and self-consistency~\cite{wang2023}. Agentic workflows~\cite{wang2025,liang2024} and iterative retrieval~\cite{shao2023,jiang2023} further strengthen reasoning and evidence use, but do not specifically target diagnostic confusion between rare conditions and their common mimics.

\noindent\textbf{Causal-filtering RAG and differentiation.}
Most closely related, CausalRAG~\cite{causalrag} filters retrieved evidence by causal relevance. In contrast, we target \emph{diagnostic discriminativeness}: evidence may be causally relevant yet insufficient to distinguish competing diagnoses. Our approach generates query-conditioned confounders that contradict patient-specific constraints and down-weights evidence shared with these alternatives. It then combines contrastive filtering, KG path mining, and multi-agent debate to constrain both evidence selection and reasoning-path verification, without relying exclusively on confounders from a fixed causal graph.

\section{Drift-Proof RAG Framework}

Drift-Proof RAG combines an unstructured medical corpus with a structured medical knowledge graph to improve diagnostic consistency in evidence selection and reasoning.

Given a diagnostic query, we decompose it into causally meaningful sub-questions and align them with a logic-guided pseudo-question pool to retrieve initial evidence. We then apply \textbf{Contrastive Causal Hypothesis Expansion}, generating plausible competing hypotheses that contradict patient-specific constraints. Evidence also retrieved for these confounders is down-weighted to emphasize diagnostically discriminative context.

In parallel, we retrieve a query-relevant subgraph and mine medically meaningful reasoning paths. A lightweight multi-agent debate filters weakly supported or inconsistent paths. Finally, we fuse the refined textual evidence and verified graph paths to generate the answer.

\subsection{Causal-Pattern Guided Pseudo-Query Module}
\label{sec:pseudo_query}

Dense retrievers optimize semantic similarity but may overlook the structured inference required for diagnosis. We therefore construct causal-pattern-guided pseudo-queries to align retrieval with diagnostic logic. Given a query $q$, we apply a pattern-conditioned transformation
\begin{equation}
\mathcal{T}:\ (q,p)\mapsto \tilde{q}^{(p)}, \qquad p\in\mathcal{P},
\label{eq:transform}
\end{equation}
where $\mathcal{P}$ contains four diagnostic causal templates: disease--complication causality ($p_1$), disease--symptom explanation ($p_2$), multi-factor etiology ($p_3$), and disease--progression pathways ($p_4$):
\begin{itemize}[nosep,leftmargin=*]
\item[$p_1$:] \textbf{Disease--complication causality} (e.g., ``Can hypertension directly cause intracerebral hemorrhage?'').
\item[$p_2$:] \textbf{Disease--symptom explanation} (e.g., ``Can hyperthyroidism explain these co-occurring symptoms?'').
\item[$p_3$:] \textbf{Multi-factor disease etiology} (e.g., ``Do vitamin B12 deficiency and hypothyroidism cause macrocytic anemia?'').
\item[$p_4$:] \textbf{Disease--progression pathways} (e.g., ``Do neuropathy and foot ulcers from diabetes progress to osteomyelitis?'').
\end{itemize}
Each $\tilde{q}^{(p)}$ captures a distinct causal view beyond lexical overlap. The design draws on structural causal reasoning~\cite{pearl2009} and clinical hypothetico--deductive reasoning~\cite{elstein2002}, extending query-side augmentation (e.g., HyDE) with explicit causal structure~\cite{gao2022}.

During preprocessing, each chunk $d\in\mathcal{D}$ is paired with pattern-indexed anchors
\begin{equation}
\mathcal{Q}(d)=\{\tilde{q}^{(p)}(d)\mid p\in\mathcal{P}\},
\label{eq:anchors}
\end{equation}
introducing causal structure into retrieval without heavy symbolic reasoning.

\subsubsection{Pseudo-query Instantiation and Multi-view Retrieval}

For a diagnostic query $q$, a reasoning-aware module identifies atomic information needs:
\begin{equation}
\mathcal{S}(q)=\{s_t\}_{t=1}^{T},
\label{eq:decompose}
\end{equation}
where each $s_t$ is a sub-intent in the reasoning chain. A pattern-conditioned generator $\gamma$ then expands these sub-intents under $\mathcal{P}$ into logic-oriented pseudo-queries:
\begin{equation}
\mathcal{Q}(q)=\bigcup_{t=1}^{T}\ \gamma (s_t;\mathcal{P}).
\label{eq:pseudo_queries}
\end{equation}
Thus, $\mathcal{Q}(q)$ provides complementary causal views of the diagnostic need.

Each pseudo-query $\tilde{q}\in\mathcal{Q}(q)$ retrieves a ranked list from the pseudo-question pool $\mathcal{Q}$. Let $\mathcal{L}(q)$ collect these lists, $\mathcal{I}(c)$ index the lists containing chunk $c$, and $r_i(c)$ and $s_i(c)$ denote its rank and similarity in list $i$. We fuse these views using calibrated Reciprocal Rank Fusion (RRF):
\begin{equation}
\mathrm{Fuse}(c)=\Bigl(\sum_{i\in\mathcal{I}(c)}\frac{1}{K_{\mathrm{rrf}}+r_i(c)}\Bigr)\cdot\bigl(1+\alpha\cdot\bar{s}(c)\bigr),
\label{eq:fuse}
\end{equation}
where $\bar{s}(c)=\frac{1}{|\mathcal{I}(c)|}\sum_{i\in\mathcal{I}(c)} s_i(c)$ is the mean similarity, $K_{\mathrm{rrf}}=60$, and $\alpha=0.1$. Ranking by $\mathrm{Fuse}(c)$ yields the final evidence pool.

\subsection{Contrastive Causal Hypothesis Expansion}
\label{sec:contrastive}

In medical QA, semantically relevant evidence may be diagnostically generic (e.g., findings shared across conditions), potentially causing reasoning drift. To address this \emph{commonality bias}, we propose Contrastive Causal Hypothesis Expansion.

Starting from the initial context, we generate \emph{counterfactual confounders}: plausible competing hypotheses inconsistent with patient-specific constraints. We retrieve evidence for these alternatives and apply contrastive penalties to chunks repeatedly matched by the confounders, favoring diagnostically discriminative context.

\paragraph{Counterfactual confounder generation}
Given query $q$ and initial textual context $\mathcal{C}^{(0)}_{\text{text}}(q)$, an LLM generates confounding hypotheses:
\begin{equation}
\mathcal{H}^{-}(q)=\{h^{-}_j\}_{j=1}^{n}=\Psi_{\text{cf}}(q,\mathcal{C}^{(0)}_{\text{text}}(q)).
\label{eq:confounders}
\end{equation}
Each $h^{-}_j$ must (i) be semantically related to $q$ and (ii) contradict patient-specific cues or constraints (e.g., a common mimic incompatible with the presentation). These competing explanations enable contrastive screening of generic evidence.

\paragraph{Confounder retrieval and interference counting}
Each confounder $h^{-}_j$ retrieves evidence from corpus $\mathcal{D}$:
\begin{equation}
\mathcal{C}^{-}(q)=\bigcup_{j=1}^{n}\mathrm{TopK}\big(R(h^{-}_j,\mathcal{D}),k\big).
\label{eq:conf_retrieval}
\end{equation}
For each initial chunk $c\in \mathcal{C}^{(0)}_{\text{text}}(q)$, its \emph{interference count} measures how often confounders retrieve it:
\begin{equation}
\mathrm{cnt}(c)=\sum_{j=1}^{n}\mathbb{I}\Big[c \in \mathrm{TopK}\big(R(h^{-}_j,\mathcal{D}),k\big)\Big],
\label{eq:cnt}
\end{equation}
where $\mathbb{I}[\cdot]$ is the indicator function. A larger $\mathrm{cnt}(c)$ indicates that more incompatible hypotheses retrieve $c$, suggesting lower diagnostic discriminativeness.

\paragraph{Contrastive down-weighting}
Let $\mathrm{score}(c)$ be the initial retrieval/fusion score. We apply an exponential penalty based on interference count:
\begin{equation}
\mathrm{score}'(c)=\mathrm{score}(c)\cdot \gamma^{\mathrm{cnt}(c)}, \quad \gamma\in(0,1).
\label{eq:downweight}
\end{equation}
We set $\gamma=0.7$ and re-rank $\mathcal{C}^{(0)}_{\text{text}}(q)$ by $\mathrm{score}'(c)$. The top-$K$ chunks form the refined context $\mathcal{C}_{\text{text}}(q)$.

\paragraph{Safeguarding necessary but non-specific evidence}
Clinically necessary but non-specific findings (e.g., fever or elevated inflammatory markers) may be penalized because they are shared across diagnoses, despite supporting rare-disease-specific cues. To limit this suppression, we introduce a \textbf{necessity floor} for chunks containing entities from the case-specific sub-questions $\mathcal{S}(q)$ (Section~\ref{sec:pseudo_query}):
\begin{equation}
\mathrm{score}'(c) = \mathrm{score}(c) \cdot \max\!\big(\gamma^{\mathrm{cnt}(c)},\ \tau \cdot \mathbb{I}[c \in \mathcal{N}(q)]\big)
\label{eq:necessity_floor}
\end{equation}
where $\mathcal{N}(q)$ contains chunks with at least one case-specific sub-question entity, and $\tau$ is the protection floor. We use a preliminary $\tau=0.5$; systematic validation remains future work (Section~\ref{sec:limitations}). For chunks in $\mathcal{N}(q)$, the penalty factor is lower-bounded by $\tau$, reducing excessive suppression while preserving contrastive down-weighting.

\subsection{Latent Logical Chain Mining}
\label{sec:chain_mining}

We construct a query-relevant subgraph $\mathcal{G}_q=\mathrm{SubGraph}(q,\mathcal{G})$ by linking query entities to graph nodes and expanding their neighborhoods within a bounded hop budget, with optional pruning. Candidate chains $\mathcal{P}(q)=\mathrm{PathMine}(\mathcal{G}_q,q)$ are mined by enumerating simple paths between query anchors; an LLM retains paths that match the diagnostic intent rather than incidental graph connections. The selected paths or supporting triples provide structured context for debate verification.

\subsection{Multi-Agent Adversarial Debate Verification}

Candidate paths from $\mathcal{G}_q$ may be structurally plausible but weakly supported or inconsistent. We therefore use a lightweight \emph{multi-agent adversarial debate} with three agents: a \textbf{Proponent} $A_{\text{pro}}$ defending query-consistent support, an \textbf{Opponent} $A_{\text{con}}$ identifying missing links or counterfactual inconsistencies, and a \textbf{Judge} $A_{\text{judge}}$ assessing factual correctness, causal relevance, and contradictions. For each path $p\in\mathcal{P}(q)$, the first two agents argue in parallel, and the Judge issues a binary verdict (\textsc{Accept}/\textsc{Reject}). Accepted paths form $\mathcal{P}^*(q)=\mathrm{DebateVerify}(\mathcal{P}(q))$ and are fused with textual evidence for generation.

\section{Experiments}

\subsection{Experimental Settings}

\paragraph{Benchmarks}
We evaluate Drift-Proof RAG on three benchmarks:
\begin{itemize}[nosep]
    \item \textbf{MIRAGE}~\cite{xiong2024}: A large-scale medical RAG suite covering Textbooks, PubMed abstracts (500k), and StatPearls to test general clinical QA under diverse retrieval noise.
    \item \textbf{GraphRAG-Bench}~\cite{xiang2025}: Assesses structural reasoning across Fact Retrieval (FR), Complex Reasoning (CR), and Contextual Summarization (CS).
    \item \textbf{MedR-Bench}~\cite{qiu2025}: A case-based clinical reasoning benchmark. We strictly use its diagnostic decision-making subset (656 rare-disease cases) to evaluate long-tail diagnosis.
\end{itemize}

\paragraph{Baselines}
We compare Drift-Proof RAG against two categories of competitive baselines:
\begin{itemize}[nosep]
    \item \textbf{MIRAGE Baselines:} We adopt the retrieval baselines implemented in \textbf{MedRAG}, including sparse retrieval (\textbf{BM25}), general-domain dense retrievers (\textbf{Contriever}~\cite{izacard2022}, \textbf{SPECTER}), and domain-specific medical retrievers (\textbf{MedCPT}~\cite{jin2023}). We also compare against hybrid fusion strategies (\textbf{RRF-2/4}) as provided in MedRAG.
    \item \textbf{GraphRAG-Bench Baselines:} We compare with state-of-the-art structured systems, including tree-based retrieval (\textbf{RAPTOR}), community-detection based methods (\textbf{GraphRAG-Global/Local}~\cite{edge2025}), dual-level retrieval (\textbf{LightRAG}), and associative linking models (\textbf{HippoRAG2}~\cite{gutierrez2025}).
\end{itemize}

\paragraph{Implementation Details}
\textbf{Retrieval Module:} We utilize \textit{bge-m3} for dense retrieval. For each query, we retrieve an initial candidate pool of 100 documents and re-rank to retain the Top-$K=5$ chunks for the final generation context.
\textbf{Drift-Proof Components:} The Causal-Pattern Guided Pseudo-Query module generates $N=4$ pseudo-questions per chunk, fused via Reciprocal Rank Fusion ($k=60$). For the Multi-Agent Adversarial Debate, we employ a single debate round ($T=1$) with three agents ($A_{\text{pro}}, A_{\text{con}}, A_{\text{judge}}$).
\textbf{Knowledge Graph Base:} We integrate UMLS and SNOMED-CT to combine broad conceptual coverage with fine-grained clinical hierarchies.
\textbf{Graph Reasoning:} We identify the Top-64 most relevant seed nodes from the query and perform a bidirectional expansion with a limit of 2 hops.

\paragraph{Evaluation Metrics}
For the MIRAGE benchmark, we report standard Accuracy. For the GraphRAG-Benchmark, we adopt a multi-dimensional evaluation protocol.
The \textbf{Answer Accuracy ($Acc$)} is calculated as a weighted hybrid score:
\begin{equation}
Acc = \alpha \cdot \text{FC} + (1-\alpha) \cdot \text{SS}
\label{eq:metric}
\end{equation}
where we set $\alpha=0.5$ to balance semantic and factual precision. $\text{FC}$ denotes Fact Check scores computed by \textbf{GPT-4o-mini} as an impartial judge to verify distinct claims, while $\text{SS}$ represents vector-based Semantic Similarity.
Additionally, we report \textbf{Coverage}, which measures the recall ratio of key gold entities present in the generated response. We acknowledge that automated evaluation via GPT-4o-mini has known limitations (see Section~\ref{sec:limitations}).

\subsection{Experiment Results}

\paragraph{Evaluation on MIRAGE-Benchmark}
Table~\ref{tab:mirage} reports medical QA accuracy on three MIRAGE corpora, comparing Drift-Proof RAG with MedRAG under Qwen3-8B and evaluating additional backbones for our method.

\begin{table*}[t]
\centering
\footnotesize
\setlength{\tabcolsep}{1.5pt}
\renewcommand{\arraystretch}{0.95}
\begin{tabular}{l l l r r r r r r}
\toprule
\textbf{Corpus} & \textbf{Method} & \textbf{Model} &
\multicolumn{1}{r}{\textbf{MMLU}} &
\multicolumn{1}{r}{\textbf{MedQA}} &
\multicolumn{1}{r}{\textbf{MedMCQA}} &
\multicolumn{1}{r}{\textbf{PubMedQA}} &
\multicolumn{1}{r}{\textbf{BioASQ}} &
\multicolumn{1}{r}{\textbf{Avg.}} \\
\midrule
\multirow{5}{*}{\textbf{Textbooks}}
  & \textbf{MedRAG} & Qwen3-8B & 86.10 & 77.12 & 63.10 & 34.80 & 59.06 & 64.04 \\
  \cmidrule(lr){2-9}
  & \multirow{4}{*}{\textbf{Drift-Proof RAG}}
  & Qwen3-8B       & \underline{87.05} & \underline{78.31} & \underline{64.31} & \underline{36.40} & \underline{72.33} & \underline{67.68} \\
  &  & Qwen3-32B  & 89.07 & 82.40 & 70.48 & 51.00 & 80.42 & 74.67 \\
  &  & DeepSeek-v3.2  & 92.75 & 91.20 & 74.51 & \textbf{56.00} & 82.52 & 79.40 \\
  &  & GPT-5.1        & \textbf{93.57} & \textbf{94.18} & \textbf{78.70} & 54.80 & \textbf{87.21} & \textbf{81.69} \\
\midrule
\multirow{5}{*}{\textbf{PubMed} (500K)}
  & \textbf{MedRAG} & Qwen3-8B & 85.99 & 77.45 & 66.24 & 33.60 & 63.59 & 65.37 \\
  \cmidrule(lr){2-9}
  & \multirow{4}{*}{\textbf{Drift-Proof RAG}}
  & Qwen3-8B       & \underline{86.40} & \underline{79.50} & \underline{66.98} & \underline{35.20} & \underline{76.21} & \underline{68.86} \\
  &  & Qwen3-32B  & 88.71 & 84.13 & 71.12 & 50.00 & 81.07 & 75.01 \\
  &  & DeepSeek-v3.2  & 93.57 & 90.10 & 76.19 & \textbf{57.20} & 83.29 & 80.07 \\
  &  & GPT-5.1        & \textbf{94.03} & \textbf{93.87} & \textbf{83.60} & 55.40 & \textbf{88.52} & \textbf{83.08} \\
\midrule
\multirow{5}{*}{\textbf{StatPearls}}
  & \textbf{MedRAG} & Qwen3-8B & 85.52 & \underline{76.73} & 64.68 & 32.00 & 66.18 & 65.02 \\
  \cmidrule(lr){2-9}
  & \multirow{4}{*}{\textbf{Drift-Proof RAG}}
  & Qwen3-8B       & \underline{86.04} & 76.36 & \underline{65.48} & \underline{34.60} & \underline{74.27} & \underline{67.35} \\
  &  & Qwen3-32B  & 88.52 & 82.25 & 72.13 & 50.40 & 79.77 & 74.61 \\
  &  & DeepSeek-v3.2  & 92.38 & 91.44 & 75.20 & \textbf{56.80} & 82.04 & 79.57 \\
  &  & GPT-5.1        & \textbf{93.94} & \textbf{94.03} & \textbf{78.99} & 55.60 & \textbf{87.22} & \textbf{81.96} \\
\bottomrule
\end{tabular}
\caption{Evaluation of Drift-Proof RAG on MIRAGE. Our method consistently outperforms the MedRAG baseline on the same backbone (see \underline{underlined} scores for Qwen3-8B) and demonstrates strong scalability with larger models. \textbf{Bold} indicates the best results per metric. MedRAG is evaluated only on Qwen3-8B due to compute budget; see Section~\ref{sec:limitations} for discussion.}
\label{tab:mirage}
\vspace{-3mm}
\end{table*}

Under the shared Qwen3-8B backbone, average accuracy improves by 3.64, 3.49, and 2.33 percentage points on Textbooks, PubMed (500K), and StatPearls, respectively. The largest gains occur on BioASQ (+13.27, +12.62, and +8.09 points across the three corpora), consistent with benefits from more diagnostically selective evidence. Improvements are not uniform across individual tasks, however, as shown by the slight MedQA decrease on StatPearls.

The framework also benefits from stronger backbones: on PubMed (500K), average accuracy rises from 68.86\% with Qwen3-8B to 83.08\% with GPT-5.1, with similar trends on Textbooks and StatPearls. These results demonstrate consistent average improvements across retrieval corpora, although the contribution of individual mechanisms requires separate analysis.

\paragraph{Evaluation on GraphRAG-Bench}
To rigorously evaluate Drift-Proof RAG, we conduct a multi-dimensional comparison on the GraphRAG-Benchmark, unifying all baselines under the Qwen2.5-14B backbone and employing GPT-4o-mini as a consistent evaluator. Table~\ref{tab:graphrag} summarizes performance across coverage and accuracy.

\begin{table}[t]
\centering
\footnotesize
\setlength{\tabcolsep}{2.5pt}
\begin{tabular}{l r r r r}
\toprule
\textbf{Model} &
\textbf{COV$_{CS}$} &
\textbf{ACC$_{CR}$} &
\textbf{ACC$_{FR}$} &
\textbf{ACC$_{CS}$} \\
\midrule
GraphRAG (global) & 38.69 & 61.40 & 40.04 & 51.10 \\
GraphRAG (local) & 37.12 & 61.64 & 49.24 & 59.01 \\
RAPTOR & 78.63 & 52.86 & 50.48 & 58.94 \\
RAG (w/ rerank) & \underline{79.32} & 56.01 & 57.56 & 61.95 \\
HippoRAG2 & 48.27 & 64.05 & 64.50 & 64.71 \\
Fast-GraphRAG & 46.29 & 62.40 & 62.03 & \underline{65.09} \\
\midrule
Drift-Proof RAG [Q] & 75.90 & \underline{67.92} & \underline{65.10} & 63.31 \\
Drift-Proof RAG [D] & 84.34 & 71.96 & 69.45 & 64.65 \\
Drift-Proof RAG [G] & \textbf{86.05} & \textbf{74.76} & \textbf{70.55} & \textbf{66.80} \\
\bottomrule
\end{tabular}
\caption{Performance (\%) on GraphRAG-Bench. ACC$_{CS}$ and ACC$_{CR}$ denote accuracy on contextual summarization and complex reasoning; ACC$_{FR}$ measures fact-retrieval accuracy; COV$_{CS}$ reports coverage of key gold entities in contextual summaries. (G: GPT-5.1, D: DeepSeek-v3.2, Q: Qwen2.5-14B)}
\label{tab:graphrag}
\vspace{-3mm}
\end{table}



With Qwen2.5-14B, Drift-Proof RAG achieves 67.92\% Complex Reasoning Accuracy (ACC$_{CR}$) and 65.10\% Fact Retrieval Accuracy (ACC$_{FR}$), surpassing HippoRAG2 by 3.87 and 0.60 percentage points, respectively. These results suggest that reasoning-aligned evidence selection benefits multi-hop inference and fact retrieval. With GPT-5.1, the corresponding scores reach 74.76\% and 70.55\%, alongside 86.05\% coverage on contextual summarization.

Overall, the gains are consistent with the value of diagnostic alignment beyond graph connectivity alone, although their magnitude varies across metrics and backbone models.

\begin{table}[t]
\centering
\footnotesize
\setlength{\tabcolsep}{2.5pt}
\renewcommand{\arraystretch}{0.95}
\begin{tabular}{l l r r}
\toprule
\textbf{Model} & \textbf{Method} &
\multicolumn{1}{r}{\textbf{All Acc.}} &
\multicolumn{1}{r}{\textbf{Rare Acc.}} \\
\midrule
\multirow{4}{*}{QwQ-32B}
 & With GPT-4o (1-turn)        & 63.74 & 64.15 \\
 & With GPT-4o (free-turn)     & 74.71 & \textbf{73.93} \\
 & Drift-Proof RAG & \textbf{75.34} & 72.10 \\
 & Drift-Proof RAG+GPT-4o & 72.39 & 70.11 \\
\midrule
\multirow{4}{*}{DeepSeek-v3.2}
 & With GPT-4o (1-turn)        & 68.65 & 71.49 \\
 & With GPT-4o (free-turn)     & 74.12 & 76.03 \\
 & Drift-Proof RAG & \textbf{76.37} & \textbf{76.43} \\
 & Drift-Proof RAG+GPT-4o & 72.07 & 72.97 \\
\midrule
\multirow{4}{*}{DeepSeek-R1}
 & With GPT-4o (1-turn)        & 71.79 & 70.67 \\
 & With GPT-4o (free-turn)     & 76.18 & 77.60 \\
 & Drift-Proof RAG & 80.83 & 78.92 \\
 & Drift-Proof RAG+GPT-4o & \textbf{81.90} & \textbf{80.44} \\
\bottomrule
\end{tabular}
\caption{Diagnostic performance across LLM backbones: our method improves rare disease accuracy by mitigating retrieval-induced drift. Gains on the MedR-Bench rare-disease subset (656 cases) are consistent across backbones.}
\label{tab:rare}
\vspace{-3mm}
\end{table}

\paragraph{Comparison with single-model diagnostic reasoning}
Table~\ref{tab:rare} compares Drift-Proof RAG with one-turn and free-turn under the same GPT-4o expert information, so the performance gap is attributable to the retrieval-reasoning framework itself. Drift-Proof RAG yields substantial gains on rare diseases across all backbones: QwQ-32B improves from 64.15\% to 72.10\% (+7.95), DeepSeek-v3.2 from 71.49\% to 76.43\% (+4.94), and DeepSeek-R1 from 70.67\% to 78.92\% (+8.25), with consistent improvements on the full set. This supports our long-tail motivation: \emph{causal pseudo-questions} expose sparse diagnostic cues, while \emph{contrastive hypothesis expansion} suppresses generic evidence shared with common-disease competitors, producing a more discriminative evidence space before reasoning.

Against free-turn, Drift-Proof RAG consistently wins on DeepSeek-v3.2 (All: 76.37\%; Rare: 76.43\%), indicating that structured evidence calibration can substitute for multi-turn interaction. On QwQ-32B and DeepSeek-R1, All Disease Acc.\ reaches 75.34\% and 80.83\%, respectively, while rare-disease results diverge: QwQ-32B is slightly below free-turn (72.10\% vs.\ 73.93\%), whereas DeepSeek-R1 is higher (78.92\% vs.\ 77.60\%). This suggests that stronger deliberation and evidence selection better converts a calibrated evidence space into rare-disease gains. Adding GPT-4o on top of Drift-Proof RAG shows backbone-dependent effects. DeepSeek-R1 further improves to 81.90\% (All) and 80.44\% (Rare), but QwQ-32B and DeepSeek-v3.2 drop (QwQ-32B: 72.39\% All, 70.11\% Rare; v3.2: 72.07\% All, 72.97\% Rare). This pattern indicates that external expert signals can provide useful knowledge but also introduce competing cues and noise; backbones with stronger filtering (e.g., R1) retain the benefits, while others are more easily perturbed, weakening the prior evidence calibration.


\subsection{Ablation Study}

\begin{figure}[t]
    \centering
    \includegraphics[width=\linewidth]{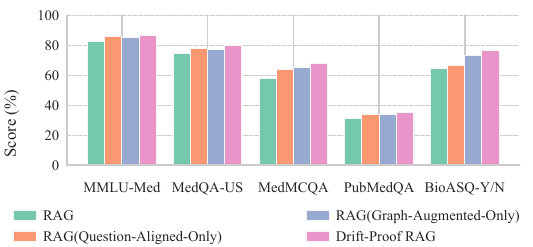}
    \caption{Ablation study of Drift-Proof RAG components on the PubMed (500K) corpus using Qwen3-8B.}
    \label{fig:ablation}
\vspace{-3mm}
\end{figure}

We first isolate the contributions of question-aligned retrieval and graph-augmented retrieval on the PubMed (500K) corpus. Figure~\ref{fig:ablation} compares vanilla RAG, each single-component variant, and the complete Drift-Proof RAG framework under the same Qwen3-8B backbone.

As shown in Fig.~\ref{fig:ablation}, both single-component variants improve over vanilla RAG across all five medical QA tasks, while the complete framework achieves the highest score on every task. The consistent advantage of the combined model indicates that question-aligned retrieval and graph-augmented retrieval provide complementary benefits: the former focuses retrieval on diagnostically relevant information needs, whereas the latter preserves structural connections among distributed evidence.

We next ablate extraction and debate using a \mbox{Qwen3-8B} extractor and an independent \mbox{Qwen3-30B-A3B} evaluator.

\begin{table}[t]
\centering
\footnotesize
\setlength{\tabcolsep}{2.5pt}
\renewcommand{\arraystretch}{0.95}
\begin{tabular}{l r r r r r}
\toprule
\textbf{Debate Round} &
\multicolumn{2}{c}{\textbf{UMLS}} &
\multicolumn{2}{c}{\textbf{UMLS + SNOMED}} &
\textbf{Cost} \\
\cmidrule(lr){2-3}\cmidrule(lr){4-5}\cmidrule(lr){6-6}
&
\multicolumn{1}{r}{\textbf{Rel.}} &
\multicolumn{1}{r}{\textbf{Corr.}} &
\multicolumn{1}{r}{\textbf{Rel.}} &
\multicolumn{1}{r}{\textbf{Corr.}} &
\multicolumn{1}{c}{\textbf{Tokens}} \\
\midrule
No Debate & 65.14 & 70.20 & 74.37 & 86.32 & 5.5K \\
+Round 1  & \textbf{66.55} & \textbf{72.15} & \textbf{75.69} & \textbf{88.01} & 12.7K \\
+Round 2  & 66.28 & 71.90 & 75.41 & 87.35 & 18.6K \\
\bottomrule
\end{tabular}
\caption{Effect of debate rounds on extraction quality under UMLS vs.\ UMLS+SNOMED with a Qwen3-8B extractor and Qwen3-30B-A3B evaluator. Rel.\ and Corr.\ denote Relevance and Correctness (\%) of mined paths; Cost is the external token count per query.}
\label{tab:debate}
\vspace{-3mm}
\end{table}

Table~\ref{tab:debate} reports the ablation study on paths extracted by \mbox{Qwen3-8B} and evaluated by \mbox{Qwen3-30B-A3B}. Incorporating SNOMED alongside UMLS markedly improves factual reliability, raising Correctness from 70.20\% (UMLS) to 86.32\% (UMLS+SNOMED) without debate, while also improving Relevance from 65.14\% to 74.37\%. Multi-agent debate provides additional gains, peaking at Round~1: under UMLS+SNOMED, Correctness increases to 88.01\% (from 86.32\%) and Relevance to 75.69\% (from 74.37\%), before slightly stabilizing in Round~2. Besides, token cost increases with debate depth: compared to no debate (5.5K), Round~1 and Round~2 require 12.7K and 18.6K tokens, respectively. Notably, the best quality is achieved at Round~1, suggesting a favorable accuracy--cost trade-off, whereas Round~2 incurs substantially higher cost with only marginal changes in Relevance/Correctness.

\section{Conclusion}

This study identifies Commonality Bias as a key driver of retrieval-induced reasoning drift in rare disease diagnosis. By enforcing diagnostic consistency through contrastive causal hypothesis expansion and multi-agent debate, Drift-Proof RAG significantly improves discriminative evidence selection over standard retrieval augmentation. Our findings confirm that mitigating generic, commonality-biased distractors bridges the gap between semantic retrieval and clinical diagnostic utility. Future work will focus on prospective clinical validation and dynamic thresholding for necessity constraints.

\section{Limitations}
\label{sec:limitations}

We identify several limitations that bound the conclusions of this study and suggest directions for future work.

First, our rare-disease evaluations rely primarily on 656 cases from MedR-Bench; a systematic, prevalence-stratified validation across diverse benchmarks remains future work. 

Second, due to compute budget constraints, baseline comparisons against MedRAG are conducted solely on the Qwen3-8B backbone, leaving its relative advantage on larger backbones unverified. 

Third, contrastive re-weighting risks down-weighting non-specific yet clinically essential findings. Although the proposed necessity floor (Section~\ref{sec:contrastive}) partially mitigates this, its protection threshold $\tau$ requires further tuning and validation against expert-annotated necessity labels. 

Fourth, our evaluations rely on benchmark gold labels and LLM-as-judge scoring (GPT-4o-mini) for GraphRAG-Bench, lacking prospective clinical studies and clinician reviews of reasoning paths.

Finally, while Table~\ref{tab:debate} reports token costs for the debate module, the end-to-end latency and total computational overhead of the full pipeline remain to be quantified. Additionally, we clarify that our use of ``causal'' terminology denotes causality-inspired diagnostic heuristics rather than formal causal inference (e.g., structural causal models or counterfactual reasoning).

\section*{Acknowledgment}
This work was supported by the National Natural Science
Foundation of China under Grant No. 62306173.


\end{document}